\documentclass[10pt,twocolumn]{article}

\usepackage[utf8]{inputenc}
\usepackage[T1]{fontenc}
\usepackage[margin=16.5mm]{geometry}
\usepackage{amsmath,amssymb,amsfonts,amsthm}
\usepackage{graphicx}
\usepackage{booktabs}
\usepackage{cite}
\usepackage{hyperref}
\usepackage{microtype}
\usepackage{xcolor}
\usepackage{url}
\usepackage{multirow}
\usepackage{placeins}

\hypersetup{
    colorlinks=true,
    linkcolor=blue!70!black,
    citecolor=blue!70!black,
    urlcolor=blue!70!black
}

\newtheorem{theorem}{Theorem}
\newtheorem{corollary}{Corollary}
\newtheorem{definition}{Definition}
\newtheorem{remark}{Remark}

\title{\textbf{\Large Machine-Checked Single-Seed Procedural XOR and Complete Two-Input Boolean Expressivity in Lean~4}\\[0.18cm]\normalsize\textbf{Constant-Storage Complex Quadratic Boundary Neurons Without Parameterized Hidden Layers}}

\author{
    \textbf{Volkan Da\u{g}l\i}\textsuperscript{1,2,*} \quad \textbf{Zerrin Da\u{g}l\i}\textsuperscript{3,4} \quad \textbf{Da\u{g}han Da\u{g}l\i}\textsuperscript{5} \\[0.12cm]
    \footnotesize\textsuperscript{1}\textit{Anadolu University, Eski\c{s}ehir, T\"{u}rkiye} $\;\bullet\;$ \textsuperscript{2}\textit{ITouch Systems, \c{C}ukurova University Technopark, Adana, T\"{u}rkiye} \\
    \footnotesize\textsuperscript{3}\textit{Mersin University, Mersin, T\"{u}rkiye} $\;\bullet\;$ \textsuperscript{4}\textit{Yusuf Kalkavan Anatolian High School, Ministry of National Education, Mersin, T\"{u}rkiye} \\
    \footnotesize\textsuperscript{5}\textit{Toros Science High School, MEV (Toros University), Mersin, T\"{u}rkiye} \\
    \footnotesize\textsuperscript{1,2}\textit{ORCID: 0009-0000-1587-8703 (dblp: 117/8590)} \quad
    \textsuperscript{3,4}\textit{ORCID: 0000-0001-9490-6425} \quad
    \textsuperscript{5}\textit{ORCID: 0009-0003-2492-8313} \\
    \footnotesize\textsuperscript{*}\textit{Corresponding author:} \texttt{ask@answerr.me} \quad \textit{Repository:} \url{https://github.com/pCwOrM/fractal-neural-synthesis}
}

\date{December 17, 2026 (v1.0.1)}

\begin{document}

\maketitle

\begin{abstract}
Since Minsky and Papert (1969), the exclusive-OR (XOR) parity task has stood as the canonical mathematical obstruction demonstrating that a single affine linear threshold unit achieves at most $3/4$ ($75\%$) accuracy without parameterized hidden layers. Preserving that affine impossibility theorem intact, we prove---both formally in the Lean~4 kernel and empirically under continuous Gaussian perturbations---that a single procedural boundary neuron parameterized by one three-scalar coordinate seed $\Theta = (c_x, c_y, s)$ over a canonical Quadro ($2\times 2$) sampling aperture resolves XOR, XNOR, and all $16/16$ two-input Boolean functions with zero parameterized hidden layers and zero stored synaptic weight matrices. Using exact dyadic rational arithmetic in $\mathbb{Q}[i]$ ($H=7$, bailout $R=2$, denominator $64$), our zero-dependency Lean~4 artifact (\texttt{XorBoundaryProof.lean}, Lean~4.21.0) machine-checks $27$ theorems with zero \texttt{sorry}, zero warnings, zero custom axioms, and zero \texttt{trustCompiler} reliance, certifying both the 1969 affine obstruction (over $\mathbb{Z}^4$ and $\mathbb{Q}^4$) and constructive $3\text{-scalar}$ witnesses for all $16/16$ Boolean gates under one globally fixed, zero-parameter boundedness predicate ($\psi_7 = 8$, requiring $0$ stored threshold bytes and fitting in $3\text{ bytes}$ as \texttt{int8}, $12\text{ bytes}$ as \texttt{float32}, or $24\text{ bytes}$ as \texttt{float64}). To distinguish smooth geometric generalization from discontinuous hash memorization, we evaluate a wide-basin $R=256$ smooth continuous Quadro seed ($16\text{ B}$ in matched \texttt{float32} including threshold $\tau$, or $28\text{ B}$--$32\text{ B}$ in \texttt{float64}) across $30$ independent Monte Carlo noise-realization batches ($12{,}000$ evaluations per noise level): while a genuine $8\text{-byte}$ SplitMix64 hash seed operating on raw IEEE~754 \texttt{float64} bits suffers immediate avalanche collapse from $100\%$ to $49.50\%$ at $\sigma = 10^{-12}$ ($49.87\%$ at $\sigma=0.15$) and the optimal max-margin affine perceptron ($x_1 + x_2 > -1$) remains capped at $75.00\%$ ($\sigma=0.15$), $74.80\%$ ($\sigma=0.25$), and $73.17\%$ ($\sigma=0.35$), our single-seed Quadro neuron achieves $95.49\%$ at $\sigma=0.15$, $91.61\%$ at $\sigma=0.25$, and $86.55\%$ at $\sigma=0.35$ (winning $30/30$ paired batches against both baselines; Bonferroni-adjusted two-sided Wilcoxon $p_{\mathrm{Bonf}} \le 1.03 \times 10^{-5}$, exact unanimous-sign $p = 1.86 \times 10^{-9}$). A global scan of $100{,}000$ random seeds confirms positive-measure abundance ($646$ valid XOR seeds, $0.646\%$: $320$ direct, $326$ inverted; linear-uniform scale sensitivity check: $209/100{,}000$, $0.209\%$).
\end{abstract}

\vspace{0.15cm}

\section{Introduction}
\label{sec:intro}

The perceptron introduced by Rosenblatt \cite{rosenblatt1958perceptron} established a clean geometric abstraction for single-unit classification: compute an affine functional $\langle \mathbf{w}, \mathbf{x} \rangle + b$ over an input vector $\mathbf{x} \in \mathbb{R}^d$ and apply a scalar threshold $\tau$. Cover's function counting theorem \cite{cover1965geometrical} showed that four points in general position in $\mathbb{R}^2$ admit exactly $14$ linearly separable dichotomies out of $2^4 = 16$, and Minsky and Papert \cite{minsky1969perceptrons} established with elementary algebraic finality that no single order-$1$ affine threshold unit can separate exclusive-OR (XOR) or its negation (XNOR), imposing an exact $3/4$ ($75\%$) accuracy ceiling on $\{-1, +1\}^2$.

Connectionist architectures overcame this barrier primarily by introducing parameterized hidden layers and stored synaptic weight matrices: backpropagation through multi-layer perceptrons (MLPs) \cite{rumelhart1986learning} and universal approximation and classification capacity theorems \cite{cybenko1989approximation, hornik1989multilayer, sontag1992feedforward} demonstrated that a strictly layered $2\text{-}2\text{-}1$ MLP ($1$ hidden layer of $2$ units; $9$ stored scalar parameters $= 36\text{ B}$ in IEEE~754 \texttt{float32}, or $7$ scalars $= 28\text{ B}$ with direct input-to-output skip connections \cite{rumelhart1986learning}) resolves XOR by forming a linear diagonal strip between two parallel hyperplanes. In parallel, non-affine single-unit mechanisms demonstrated that parity need not require a multi-layer network when the internal computational primitive departs from order-$1$ affine summation: Minsky and Papert \cite{minsky1969perceptrons} and Giles and Maxwell \cite{giles1987highorder} analyzed high-order polynomial units (such as the bilinear gate $\mathbb{I}[x_1 x_2 < 0]$); Nitta \cite{nitta2003solving, nitta2004orthogonality} resolved XOR with a single complex-valued neuron exhibiting orthogonal decision boundaries; and Gidon et~al.\ \cite{gidon2020dendritic} discovered biological dendritic calcium action potentials (dCaAPs) enabling single human layer~2/3 cortical pyramidal neurons to compute XOR-like non-monotonic responses without auxiliary interneurons.

\begin{figure*}[t]
\centering
\includegraphics[width=0.98\textwidth]{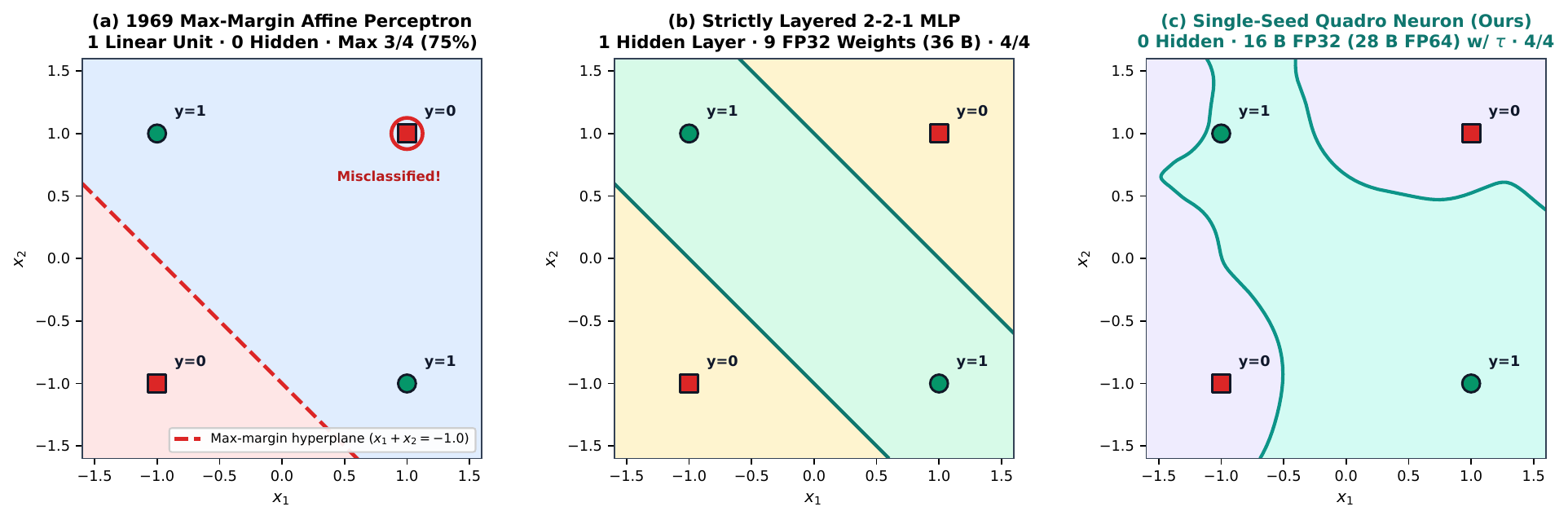}
\caption{Geometric comparison of three paradigms on the centered XOR domain $\{-1, +1\}^2$: \textbf{(a)} The 1969 symmetric max-margin affine perceptron \cite{minsky1969perceptrons} ($x_1 + x_2 > -1.0$, matching Lean~4 Theorem~5) achieves the mathematically sharp $3/4$ ($75\%$) ceiling and necessarily misclassifies one corner. \textbf{(b)} The strictly layered $2\text{-}2\text{-}1$ MLP \cite{rumelhart1986learning} uses $1$ hidden layer ($2$ units) and $9$ stored \texttt{float32} weights ($36\text{ B}$) to form two parallel linear boundaries. \textbf{(c)} Our single-seed Quadro procedural boundary neuron uses $0$ parameterized hidden layers and $0$ stored weight matrices ($16\text{ B}$ in \texttt{float32} or $28\text{ B}$ in \texttt{float64} with threshold $\tau$) to separate XOR via the intrinsic non-convex geometry of the complex quadratic escape field.}
\label{fig:paradigm}
\end{figure*}

Building upon our framework of \emph{Fractal Neural Synthesis (FNS~v4.0)} \cite{dagli2026fns} and \emph{Orbital Error Dynamics (OED~v4.0)} \cite{dagli2026oed}, this paper studies a distinct foundational question: \emph{can a single, globally fixed, parameter-free complex quadratic dynamical law---indexed solely by a three-scalar coordinate seed $\Theta = (c_x, c_y, s)$ with zero parameterized hidden layers and zero stored weight matrices---be formally machine-checked to resolve XOR and span all $16/16$ two-input Boolean functions under a single fixed predicate, while retaining smooth continuous generalization under Gaussian noise?}

\subsection{Epistemic Clarity on the 1969 Theorem}
To prevent any ambiguity, we state our mathematical position upfront: \textbf{we do not refute Minsky and Papert's 1969 theorem.} Rather, we machine-check its exact algebraic impossibility for both XOR and XNOR over both $\mathbb{Z}^4$ and $\mathbb{Q}^4$ inside the exact same Lean~4 file that certifies our constructive solution. Nor do we claim that Quadro is the unique non-affine single-unit mechanism or margin-optimal against hand-crafted bilinear XOR gates such as $\mathbb{I}[x_1 x_2 < 0]$ \cite{giles1987highorder}. Our contribution is that \emph{one task-agnostic, globally fixed dynamical plane} ($f_c(z) = z^2 + c$ along $\partial\mathcal{M}$ \cite{douady1984etude, milnor2006dynamics}) indexed solely by a $3\text{-scalar}$ coordinate window simultaneously realizes all $16/16$ two-input Boolean functions with zero threshold bytes in Lean~4, while serving as the minimal atomic primitive of constant-storage procedural synthesis (Fig.~\ref{fig:paradigm}).

\subsection{Core Contributions}
Isolating the canonical \textbf{Quadro ($2\times 2$) sampling aperture}, this study delivers four reproducible contributions:
\begin{enumerate}
    \item \textbf{Zero-Threshold-Byte Machine-Checked Lean~4 Verification (\texttt{0 sorry}):} A self-contained, zero-dependency Lean~4.21.0 formalization (\texttt{XorBoundaryProof.lean}, $27$ theorems, $0$ warnings) certifying in exact $\mathbb{Q}[i]$ arithmetic (with structurally positive denominators) both the 1969 affine impossibility over $\mathbb{Z}^4$ and $\mathbb{Q}^4$ (Theorems~1--6) and constructive $3\text{-scalar}$ witnesses for XOR, XNOR, and \textbf{all $16/16$ two-input Boolean functions} under ONE globally fixed, zero-parameter boundedness predicate ($\psi_7(c) = 8$, requiring \textbf{$0$ stored threshold bytes}, Theorems~7--25). Theorem~26 certifies structurally that all $16$ witnesses fit in $3$ signed \texttt{int8} bytes ($3\text{ B}$; bit-exact in $12\text{ B}$ \texttt{float32} and $24\text{ B}$ \texttt{float64}).
    \item \textbf{Smooth Continuous Basin vs.\ Genuine SplitMix64 Avalanche Control:} Across $30$ independent Monte Carlo noise-realization batches ($12{,}000$ continuous evaluations per noise level $\sigma \in [0, 0.35]$), we benchmark against both the symmetric max-margin 1969 affine perceptron ($x_1 + x_2 > -1.0$) and a genuine $8\text{-byte}$ (\texttt{uint64}) SplitMix64 seed (\texttt{seed = 17}) hashing raw IEEE~754 \texttt{float64} input bits with zero \texttt{if/elif} shortcuts or rounding. While SplitMix64 collapses instantaneously to $49.50\%$ at $\sigma = 10^{-12}$ ($49.87\%$ at $\sigma=0.15$) and the optimal max-margin linear perceptron remains capped at $75.00\% / 74.80\% / 73.17\%$, our continuous smooth Quadro seed preserves $95.49\%$ at $\sigma=0.15$, $91.61\%$ at $\sigma=0.25$, and $86.55\%$ at $\sigma=0.35$---identically in both \texttt{float64} and matched-precision \texttt{float32} ($16\text{ B}$ total including $\tau$)---winning $30/30$ paired batches against both baselines ($p_{\mathrm{Bonf}} \le 1.03 \times 10^{-5}$, exact unanimous-sign $p = 1.86 \times 10^{-9}$).
    \item \textbf{Positive-Measure Seed-Space Abundance:} Across $100{,}000$ random seeds drawn uniformly over the bounded coordinate box $(c_x, c_y, \ell)$ (log-uniform in aperture $s = 10^{-\ell}$), $646$ ($0.646\%$: $320$ direct, $326$ inverted; max margin $\Delta = 0.6687$) solve XOR strictly; a sensitivity scan under linear-uniform $s$ confirms $209/100{,}000$ ($0.209\%$, max $\Delta = 0.7495$), establishing robust positive measure regardless of scale prior.
    \item \textbf{Apples-to-Apples Precision Accounting and Open Artifacts:} We compare every paradigm at matched precision (\texttt{int8}, \texttt{float32}, and \texttt{float64}), report the noisy accuracy of the $H=7$ Lean~4 witness itself transparently, and release portable zero-hardcoded-path code, SHA-256 sealed telemetry, and Lean~4 proofs.
\end{enumerate}

\section{Formal Formulation: The Single-Seed Quadro Boundary Neuron}
\label{sec:formulation}

\subsection{The 1969 Affine Linear Obstruction}
Consider the centered two-input domain $\mathcal{X} = \{-1, +1\}^2$ (bijectively equivalent to $\{0, 1\}^2$ via $u_j = 2 b_j - 1$) with the XOR target $y_{\oplus}(-1,-1) = y_{\oplus}(+1,+1) = 0$ and $y_{\oplus}(-1,+1) = y_{\oplus}(+1,-1) = 1$. Any affine threshold unit $h_{\mathrm{aff}}(x_1, x_2) = \mathbb{I}[w_1 x_1 + w_2 x_2 + b > \tau]$ over $\mathbb{R}^4$ separating XOR must satisfy four simultaneous inequalities:
\begin{align}
    -w_1 - w_2 + b &\le \tau, & w_1 + w_2 + b &\le \tau, \nonumber \\
    -w_1 + w_2 + b &> \tau,   & w_1 - w_2 + b &> \tau.
    \label{eq:affine_inconsistent}
\end{align}
Summing the top row yields $2b \le 2\tau$, while summing the bottom row yields $2b > 2\tau$, an immediate contradiction valid over any ordered additive group ($\mathbb{Z}$, $\mathbb{Q}$, or $\mathbb{R}$). Conversely, setting $(w_1, w_2, b, \tau) = (1, 1, 0, -1)$ (i.e., $x_1 + x_2 > -1$) separates $(-1,-1)$ (at $x_1+x_2 = -2$) symmetrically from $(-1,+1)$ and $(+1,-1)$ (both at $x_1+x_2 = 0$) at maximal Euclidean margin $1/\sqrt{2} \approx 0.707$, misclassifying only $(+1,+1)$ and establishing that $3/4 = 75\%$ is the sharp affine ceiling.

\subsection{Canonical Quadro (\texorpdfstring{$2\times 2$}{2x2}) Procedural Boundary Operator}
Rather than multiplying $\mathbf{x}$ by stored synaptic weight matrices, a \emph{single-seed procedural boundary neuron} maps continuous inputs $(x_1, x_2) \in \mathbb{R}^2$ into a local window of the complex quadratic parameter plane anchored by a $3\text{-scalar}$ coordinate seed $\Theta = (c_x, c_y, s)$ with $s > 0$. Storing $s$ directly ensures that every dyadic Lean~4 witness ($c_x, c_y, s \in 64^{-1}\mathbb{Z}$) is bit-exact in IEEE~754 \texttt{float32} ($12\text{ B}$) and \texttt{float64} ($24\text{ B}$), as well as in $3\text{ bytes}$ of signed \texttt{int8} numerators.\footnote{In log-scale global sampling (Section~\ref{sec:abundance}), we write $\ell = -\log_{10} s$ (a unit prefactor convention shifted by $\Delta\ell = \log_{10} 1.6 \approx 0.2041$ relative to OED~v4.0's $s(\ell) = 1.6 \times 10^{-\ell}$ \cite{dagli2026oed}).}

\begin{definition}[Canonical Quadro Boundary Neuron]
\label{def:quadro}
Given a persistent $3\text{-scalar}$ coordinate seed $\Theta = (c_x, c_y, s)$ with spatial aperture half-width $s > 0$, the canonical \textbf{Quadro ($2\times 2$) sampling map} projects any input $(x_1, x_2) \in \mathbb{R}^2$ to the complex parameter
\begin{equation}
    c_{\Theta}(x_1, x_2) = (c_x + s x_1) + i\,(c_y + s x_2) \in \mathbb{C}.
    \label{eq:quadro_map}
\end{equation}
Starting from $z_0 = 0$, the deterministic complex quadratic recurrence \cite{douady1984etude, milnor2006dynamics}
\begin{equation}
    z_{k+1} = z_k^2 + c_{\Theta}(x_1, x_2), \qquad k = 0, 1, \dots, M_{\max} - 1,
    \label{eq:quad_iter}
\end{equation}
generates an escape-time potential $\psi(c_{\Theta}(x_1, x_2))$, and the neuron outputs a binary decision through a single monotone real scalar threshold $\tau$:
\begin{equation}
    \hat{y}_{\Theta,\tau}(x_1, x_2) = \mathbb{I}\!\left[\psi\!\left(c_{\Theta}(x_1, x_2)\right) \ge \tau\right].
    \label{eq:quadro_pred}
\end{equation}
\end{definition}

We evaluate the escape potential $\psi$ in two clearly distinguished regimes:
First, for exact machine-checked verification in $\mathbb{Q}[i]$ (Section~\ref{sec:lean4}), we use classical bailout $R = 2$ ($|z_k|^2 > 4$) over finite horizon $H = 7$, defining $\psi_7(c) \in \{1, \dots, 8\}$ as the smallest $k \in \{1,\dots,7\}$ with $|z_k|^2 > 4$, or $H + 1 = 8$ if the orbit stays bounded through step $7$. Crucially, fixing $\tau = 8$ globally reduces Eq.~\eqref{eq:quadro_pred} to the zero-parameter boundedness predicate $\psi_7(c) = 8$ across all $16/16$ Boolean gates.
Second, for smooth continuous noise generalization (Section~\ref{sec:empirical}), following FNS~v4.0 \cite{dagli2026fns} and OED~v4.0 \cite{dagli2026oed}, we set $R = 256$ and $M_{\max} = 64$, evaluating the smooth normalized escape potential (updating $z_k = z_{k-1}^2 + c$ before checking $|z_k| > R$ for $k = 1, \dots, M_{\max}$):
\begin{equation}
    \tilde{\nu}(c) =
    \begin{cases}
        1, & n = \infty, \\[3pt]
        \operatorname{clip}_{[0,1]}\!\left(\frac{n+1-\log_2(\ln|z_n|/\ln R)}{M_{\max}}\right), & n \le M_{\max},
    \end{cases}
    \label{eq:smooth_nu}
\end{equation}
where $n = \min\{k \in \{1,\dots,M_{\max}\} : |z_k| > R\}$ is the first escape index ($n=\infty$ if $|z_k| \le R$ for all $k \le M_{\max}$; mapping bounded orbits to $1$ maintains monotonic alignment with $\psi_7 \in \{1,\dots,8\}$). Choosing $R = 256$ compresses interior escape-shell jumps to $\Delta\tilde{\nu} = O(|c|/(M_{\max} R^2 \ln R)) \approx 3.1 \times 10^{-8} |c|$ \cite{dagli2026fns, dagli2026oed}, yielding wide, smooth continuous decision basins around valid corners.

\begin{remark}[Parameterized Hidden Layers vs.\ Fixed-Law Recurrence Depth]
A careful reader may ask whether unrolling $z_{k+1} = z_k^2 + c$ for $k \le H$ steps constitutes a depth-$H$ network. We state the distinction precisely across two orthogonal axes. Algebraically, Eq.~\eqref{eq:quad_iter} \emph{is} a depth-$H$ (or $M_{\max}$) weight-tied, parameter-free recurrent residual polynomial circuit over $\mathbb{C}$: already at $k=2$, $z_2 = c^2 + c$ introduces bivariate multiplicative cross-terms $x_1 x_2$ and quadratic curvature, and $|z_H(c)|^2$ is a degree-$2^H$ real polynomial in $(x_1, x_2)$ (degree $128$ at $H=7$). Unlike a univariate monotone activation such as $\tanh(\mathbf{w}^\top\mathbf{x}+b)$---which preserves affine half-space separability---$\psi \circ c_\Theta : \mathbb{R}^2 \to \mathbb{R}$ is a bivariate non-monotonic dynamical primitive that exits Minsky and Papert's order-$1$ affine class. What the Quadro neuron eliminates is \emph{parameterized hidden layers and stored synaptic weight matrices} ($W_1, W_2$): rather than learning task-specific multi-layer tensors (or hand-crafting a dedicated bilinear gate such as $\mathbb{I}[x_1 x_2 < 0]$ \cite{minsky1969perceptrons, giles1987highorder}), one globally fixed, zero-parameter algebraic law indexed solely by a $3\text{-scalar}$ window $(c_x, c_y, s)$ spans all $16/16$ two-input Boolean functions under a single monotone scalar threshold.
\end{remark}

\begin{remark}[Geometric Origin of Single-Seed Parity]
By Cover's function counting theorem \cite{cover1965geometrical}, four points in general position in $\mathbb{R}^2$ admit exactly $C(4,3) = 2\sum_{k=0}^{2}\binom{3}{k} = 14$ linearly separable dichotomies; XOR and XNOR are the unique two exceptions out of $2^4 = 16$. The connectedness locus boundary $\partial\mathcal{M}$ of $f_c(z) = z^2 + c$ \cite{douady1984etude, milnor2006dynamics} is a compact, non-convex fractal set of Hausdorff dimension $2$ \cite{shishikura1998hausdorff}, approached from the exterior by smooth real-algebraic escape lemniscates $\{|P_k(c)|^2 = R^2\}$ of degree $2^k$ rich in pinched filaments, cusps, and saddle-like fjords. Whenever an axis-aligned Quadro square centered at $(c_x, c_y)$ straddles a diagonal filament or cusp so that opposite corners $(-1,+1)$ and $(+1,-1)$ reside in a slower-escaping tongue while $(-1,-1)$ and $(+1,+1)$ escape rapidly (or vice versa), Eq.~\eqref{eq:quadro_pred} induces a non-convex XOR partition directly from a single $3\text{-scalar}$ coordinate seed.
\end{remark}

\section{Machine-Checked Formal Verification in Lean~4}
\label{sec:lean4}

Floating-point evaluations near chaotic boundaries can suffer from rounding artifacts or unverified edge cases. To establish complete mathematical certainty, we formalize the algebraic obstruction of 1969 and our single-seed procedural resolution in \textbf{Lean~4.21.0} \cite{demoura2021lean4} (\texttt{XorBoundaryProof.lean}), extending our broader formal-methods program \cite{dagli2026lean4oed}.

\subsection{Exact Rational Arithmetic and Zero-Threshold Structure}
Our Lean~4 artifact uses \textbf{zero external dependencies} (pure Lean~4 standard kernel, no Mathlib overhead) and defines an exact rational type \texttt{ExactRat} encoding $p / (\mathrm{denPred} + 1) \in \mathbb{Q}$, which guarantees $\mathrm{den} > 0$ structurally by type (\texttt{ExactRat.den\_pos}) and reduces fractions via \texttt{Nat.gcd}. The bailout test $|z_k|^2 > 4$ is evaluated via exact cleared-denominator integer arithmetic:
\begin{equation}
    p_r^2 q_i^2 + p_i^2 q_r^2 > 4 q_r^2 q_i^2,
\end{equation}
avoiding floating-point rounding and real-number axioms completely. A key structural finding of our formal audit is that across all $16$ certified dyadic witnesses (denominator $64$), every positive output corner stays bounded through horizon $H = 7$ ($\psi_7 = 8$) while every negative output corner escapes by step $k \le 7$. Consequently, our Lean~4 \texttt{QuadroSeed} structure stores \textbf{only $3$ coordinates} \texttt{(cxNum, cyNum, sNum)} with \textbf{zero threshold field}, evaluated under the single fixed zero-parameter predicate $\mathrm{evalQuadro}(\mathrm{seed}, x_1, x_2) = \mathrm{decide}(\mathrm{escapeIterH7}(c) = 8)$.

\begin{figure*}[t]
\centering
\includegraphics[width=0.96\textwidth]{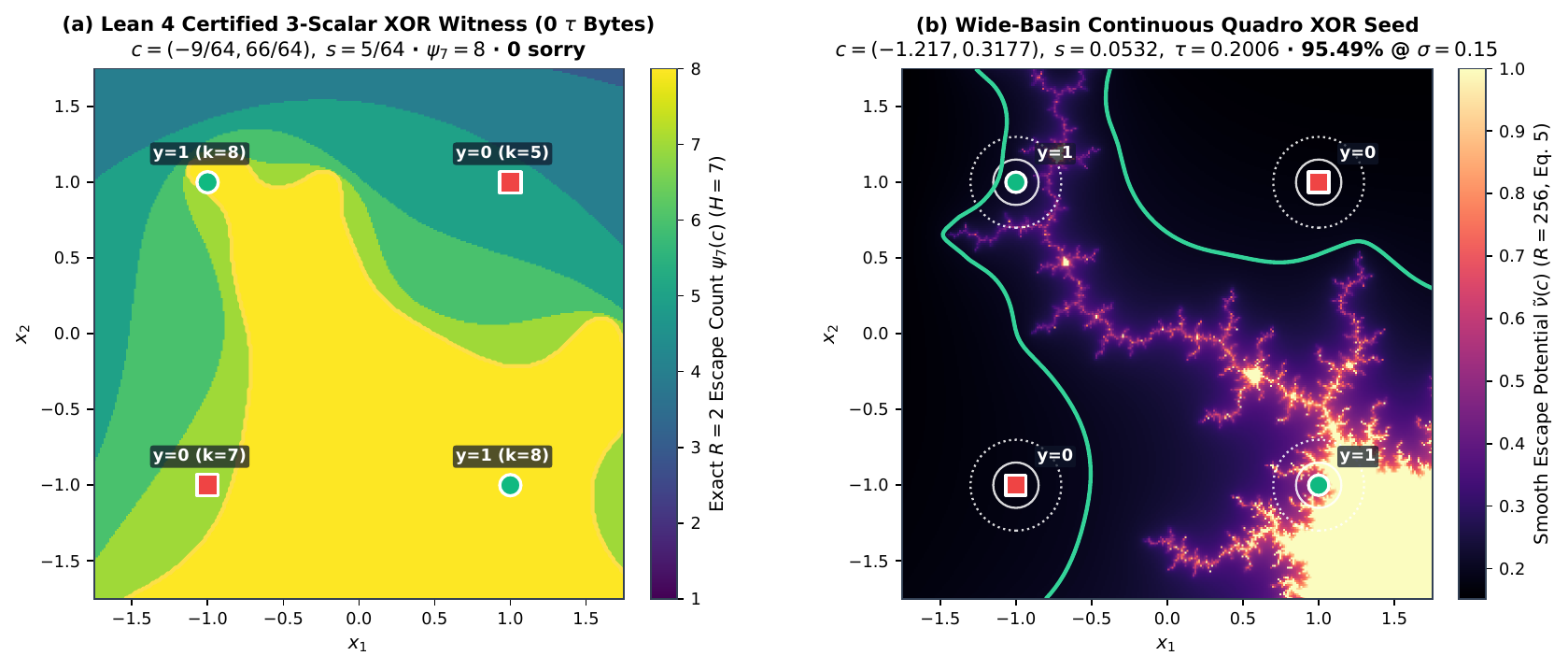}
\caption{Decision surfaces of single-seed Quadro XOR neurons in the input plane $(x_1, x_2) \in [-1.75, 1.75]^2$: \textbf{(a)} Exact Lean~4 certified $3\text{-scalar}$ dyadic witness $c = (-9/64, 66/64)$, $s = 5/64$ ($H=7, R=2$, fixed predicate $\psi_7 = 8$, $0$ threshold bytes), yielding exact rational escape counts $[7, 8, 8, 5]$ with zero \texttt{sorry}. \textbf{(b)} Wide-basin continuous $R=256$ smooth Quadro XOR seed $c = (-1.2170, +0.3177)$, $s = 0.0532$, $\tau = 0.2006$ (direct polarity $+1$, faithful Eq.~\eqref{eq:smooth_nu}), overlaid with $1\sigma$ ($\sigma=0.15$, solid) and $2\sigma$ ($\sigma=0.30$, dotted) Gaussian circles around each corner, visually explaining the $95.49\%$ accuracy at $\sigma=0.15$.}
\label{fig:surfaces}
\end{figure*}

\subsection{Summary of the 27 Certified Theorems}
Executing \texttt{lean XorBoundaryProof.lean} compiles with exit code $0$, \textbf{zero warnings}, \textbf{zero \texttt{sorry}}, zero custom axioms, and zero \texttt{trustCompiler} ($27$ numbered theorems + $2$ helpers = $29$ raw declarations, Lean~4.21.0 CI):

\begin{theorem}[1969 Affine Impossibility Over $\mathbb{Z}^4$ and $\mathbb{Q}^4$ \& Sharp $3/4$ Ceiling; Lean~4 Theorems~1--6]
\label{thm:1969}
Neither XOR nor XNOR admits an affine separator on $\{0,1\}^2$ or on the centered domain $\{-1,+1\}^2$ over $\mathbb{Z}^4$ (Theorems~1--4, including functional impossibility over \texttt{evalAffine}), and XOR admits no exact rational affine separator over $\mathbb{Q}^4$ (\texttt{ExactRat}, Theorem~6; the same two-line identity in Eq.~\eqref{eq:affine_inconsistent} extends directly to $\mathbb{R}^4$). Conversely, Theorem~5 (\texttt{affine\_linear\_achieves\_three\_of\_four}) certifies the symmetric max-margin witness $x_1 + x_2 > -1$ achieving $3/4 = 75\%$ accuracy.
\end{theorem}

\begin{theorem}[Constructive Zero-Threshold XOR \& XNOR; Lean~4 Theorems~7--10]
\label{thm:xor}
Under the exact rational Quadro operator ($H=7, R=2, \mathrm{den}=64$) and globally fixed predicate $\psi_7 = 8$ ($0$ threshold bytes):
\begin{enumerate}
    \item The $3\text{-scalar}$ seed $c_{\mathrm{XOR}} = (-9/64, +66/64)$, $s = 5/64$ yields exact corner escape spectrum $[7, 8, 8, 5]$ (Theorem~7) and satisfies $\forall x_1, x_2 \in \mathrm{Bool},\; \mathrm{evalQuadro}(\mathrm{seedXOR}, x_1, x_2) = x_1 \oplus x_2$ (Theorem~8).
    \item The $3\text{-scalar}$ seed $c_{\mathrm{XNOR}} = (-9/64, +3/64)$, $s = 35/64$ yields exact spectrum $[8, 6, 7, 8]$ (Theorem~9) and satisfies $\mathrm{evalQuadro}(\mathrm{seedXNOR}, x_1, x_2) = \neg(x_1 \oplus x_2)$ (Theorem~10).
\end{enumerate}
\end{theorem}

\begin{theorem}[Complete $16/16$ Boolean Expressivity with Zero Threshold Bytes; Lean~4 Theorems~11--25]
\label{thm:complete16}
Every two-input Boolean function $f : \mathrm{Bool} \to \mathrm{Bool} \to \mathrm{Bool}$ is realized identically on all four inputs by a single $3\text{-scalar}$ Quadro seed under the globally fixed zero-parameter predicate $\psi_7(c) = 8$ (Theorem~25, composing individual certified gate Theorems~8, 10, and 11--24). In particular, constant gates \texttt{FALSE} ($[1,1,1,1]$) and \texttt{TRUE} ($[8,8,8,8]$) are genuinely realized by fast-escaping and bounded seeds rather than vacuous thresholds.
\end{theorem}

\begin{corollary}[Structural $3\text{-Byte}$ \texttt{int8} Bound \& Unified 1969 Separation; Lean~4 Theorems~26--27]
\label{cor:unified}
Every one of the $16$ certified witnesses satisfies $-128 \le c_x\cdot 64, c_y\cdot 64 \le 127$ and $0 < s\cdot 64 \le 127$, fitting structurally into $3$ signed \texttt{int8} bytes ($3\text{ B}$; bit-exact in $12\text{ B}$ \texttt{float32} and $24\text{ B}$ \texttt{float64}) with $0$ threshold bytes (Theorem~26, \texttt{all\_16\_seeds\_fit\_in\_3\_int8\_bytes}). Theorem~27 directly unifies \texttt{evalAffine} impossibility with $100\%$ \texttt{evalQuadro} XOR solvability inside one machine-checked statement.
\end{corollary}

\begin{figure*}[p]
\centering
\includegraphics[width=0.90\textwidth]{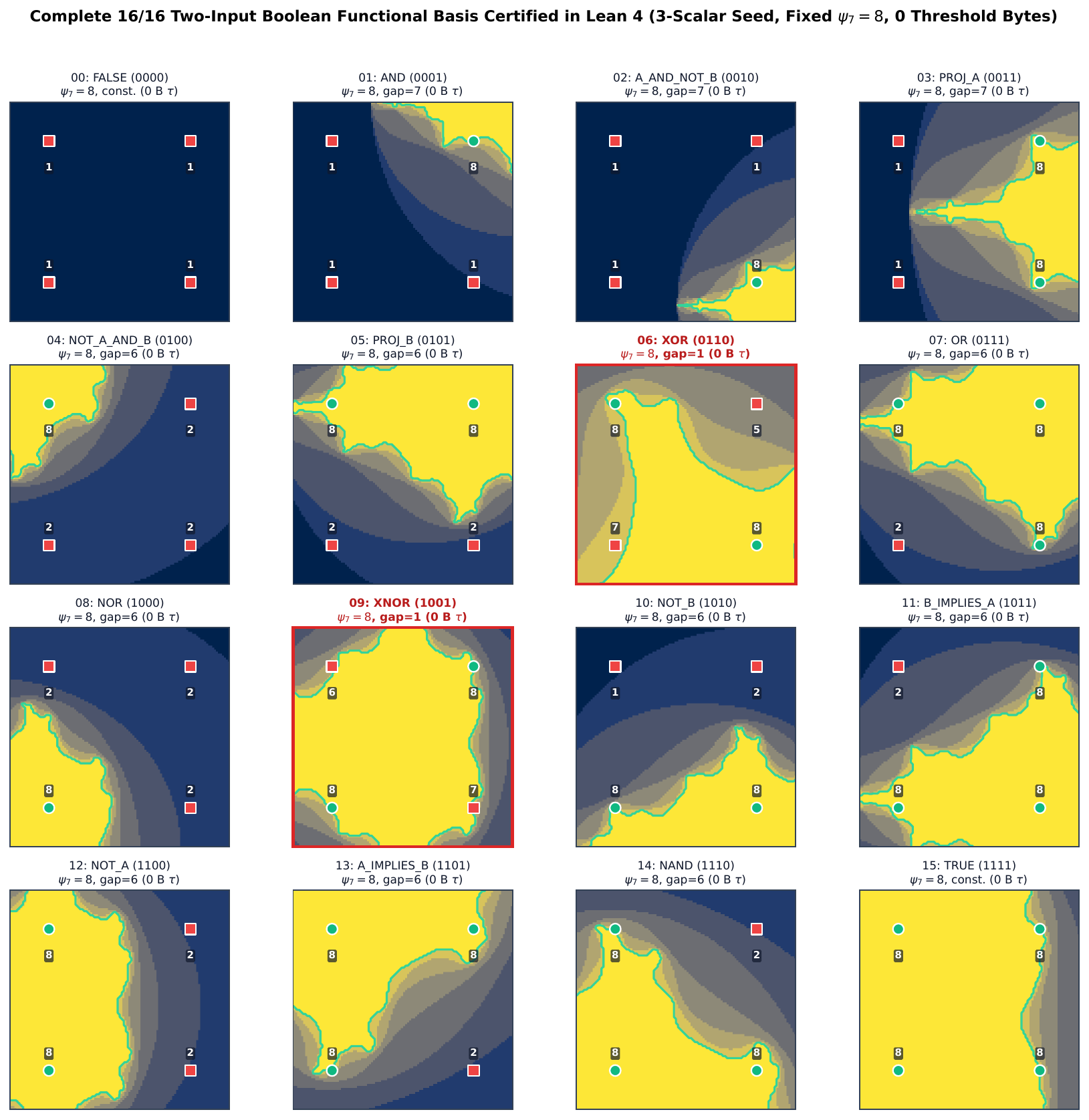}
\caption{Complete $4\times 4$ visual gallery of all $16/16$ two-input Boolean functions machine-checked in Lean~4 (\texttt{XorBoundaryProof.lean}) under the single globally fixed zero-parameter predicate $\psi_7(c) = 8$ ($0$ stored threshold bytes). Each tile displays the exact $R=2$ finite-horizon ($H=7$) escape-iteration field over $[-1.55, 1.55]^2$, the $\psi_7 = 8$ decision contour (mint curve), corner labels (green circles $y=1$, red squares $y=0$), and exact escape counts $k \in \{1,\dots,8\}$. Crimson frames highlight the two classically non-linearly separable gates: \textbf{06: XOR} and \textbf{09: XNOR}.}
\label{fig:gallery16}
\end{figure*}

The Lean~4 kernel's \texttt{\#print axioms} audit across all $12$ exported headline theorems confirms strict axiomatic purity:
\begin{itemize}\footnotesize\raggedright
    \item \texttt{quadro\_xor\_exact\_spectrum}, \texttt{quadro\_single\_seed\_solves\_xor}, \texttt{quadro\_xnor\_exact\_spectrum}, \texttt{quadro\_single\_seed\_solves\_xnor}, \texttt{complete\_16\_boolean\_expressivity}, \texttt{all\_16\_seeds\_fit\_in\_3\_int8\_bytes}: \texttt{[propext]}
    \item \texttt{minsky\_papert\_1969\_xor\_impossibility}, \texttt{evalAffine\_xor\_impossibility}, \texttt{centered\_xnor\_impossibility}, \texttt{rational\_xor\_impossibility}, \texttt{affine\_linear\_achieves\_three\_of\_four}, \texttt{unified\_1969\_wall\_and\_procedural\_resolution}: \texttt{[propext, Quot.sound]}
\end{itemize}
Notably, every constructive Boolean witness and the $16/16$ completeness theorem rely solely on \texttt{[propext]} (neither \texttt{Classical.choice} nor \texttt{Lean.ofReduceBool}/\texttt{trustCompiler} is invoked). Table~\ref{tab:16gates} lists all $16$ certified $3\text{-scalar}$ seeds, and Fig.~\ref{fig:gallery16} visualizes all $16$ corresponding decision landscapes.

\begin{table*}[t]
\centering
\footnotesize
\caption{Complete $16/16$ Two-Input Boolean Functional Basis Machine-Checked in Lean~4 (\texttt{XorBoundaryProof.lean}, $H=7$, $R=2$, dyadic denominator $64$, globally fixed zero-parameter predicate $\psi_7(c) = 8$, $0$ stored threshold bytes, $0$ \texttt{sorry}). All $16$ seeds fit structurally in $3$ signed \texttt{int8} bytes ($3\text{ B}$; bit-exact in $12\text{ B}$ \texttt{float32} and $24\text{ B}$ \texttt{float64}). Truth-table order: $(0,0),(0,1),(1,0),(1,1) \leftrightarrow (-1,-1),(-1,+1),(+1,-1),(+1,+1)$. Non-linearly separable gates (\textbf{XOR}, \textbf{XNOR}) are highlighted.}
\label{tab:16gates}
\begin{tabular}{@{}r l c c c c c c@{}}
\toprule
\textbf{ID} & \textbf{Boolean Gate} & \textbf{Truth Table} & $c_x$ ($/64$) & $c_y$ ($/64$) & $s$ ($/64$) & \textbf{Gap} & \textbf{Exact Corner Iters $[k_{00}, k_{01}, k_{10}, k_{11}]$} \\
\midrule
00 & \texttt{FALSE}        & \texttt{0000} & $-120$ & $-67$ & $3$  & const. & $[1,\,1,\,1,\,1]$ \\
01 & \texttt{AND}          & \texttt{0001} & $-108$ & $-69$ & $44$ & $7$ & $[1,\,1,\,1,\,8]$ \\
02 & \texttt{A\_AND\_NOT\_B}& \texttt{0010} & $-122$ & $+61$ & $46$ & $7$ & $[1,\,1,\,8,\,1]$ \\
03 & \texttt{PROJ\_A}      & \texttt{0011} & $-106$ & $0$   & $26$ & $7$ & $[1,\,1,\,8,\,8]$ \\
04 & \texttt{NOT\_A\_AND\_B}& \texttt{0100} & $+37$  & $-70$ & $33$ & $6$ & $[2,\,8,\,2,\,2]$ \\
05 & \texttt{PROJ\_B}      & \texttt{0101} & $-46$  & $-42$ & $44$ & $6$ & $[2,\,8,\,2,\,8]$ \\
\textbf{06} & \textbf{\texttt{XOR} (non-linear)} & \textbf{\texttt{0110}} & \textbf{$-9$} & \textbf{$+66$} & \textbf{$5$} & \textbf{$1$} & \textbf{$[7,\,8,\,8,\,5]$} \\
07 & \texttt{OR}           & \texttt{0111} & $-50$  & $-30$ & $40$ & $6$ & $[2,\,8,\,8,\,8]$ \\
08 & \texttt{NOR}          & \texttt{1000} & $+34$  & $+55$ & $35$ & $6$ & $[8,\,2,\,2,\,2]$ \\
\textbf{09} & \textbf{\texttt{XNOR} (non-linear)} & \textbf{\texttt{1001}} & \textbf{$-9$} & \textbf{$+3$} & \textbf{$35$} & \textbf{$1$} & \textbf{$[8,\,6,\,7,\,8]$} \\
10 & \texttt{NOT\_B}       & \texttt{1010} & $-41$  & $+66$ & $39$ & $6$ & $[8,\,1,\,8,\,2]$ \\
11 & \texttt{B\_IMPLIES\_A}& \texttt{1011} & $-52$  & $+33$ & $38$ & $6$ & $[8,\,2,\,8,\,8]$ \\
12 & \texttt{NOT\_A}       & \texttt{1100} & $+25$  & $+3$  & $34$ & $6$ & $[8,\,8,\,2,\,2]$ \\
13 & \texttt{A\_IMPLIES\_B}& \texttt{1101} & $+7$   & $-54$ & $17$ & $6$ & $[8,\,8,\,2,\,8]$ \\
14 & \texttt{NAND}         & \texttt{1110} & $+6$   & $+55$ & $16$ & $6$ & $[8,\,8,\,8,\,2]$ \\
15 & \texttt{TRUE}         & \texttt{1111} & $+9$   & $+6$  & $20$ & const. & $[8,\,8,\,8,\,8]$ \\
\bottomrule
\end{tabular}
\end{table*}

\section{Empirical Validation: Continuous Noisy XOR and Seed-Space Abundance}
\label{sec:empirical}

A natural critique asks: \emph{does resolving discrete XOR from a compact seed differ structurally from a discontinuous pseudorandom hash function (such as an $8\text{-byte}$ SplitMix64 seed) that maps the four exact corners to $[0, 1, 1, 0]$?} This comparison tests the boundary between \textbf{smooth geometric procedural computation} and \textbf{cryptographic hash memorization}: a hash oracle exhibits the \emph{avalanche effect}, flipping to $50\%$ random chance under any floating-point perturbation $\sigma > 0$, whereas the smooth $R=256$ potential $\tilde{\nu}(c)$ induces an open continuous decision basin around every corner.

\subsection{Experimental Protocol and Baselines}
Because our exact $H=7$ Lean~4 witness (\texttt{seedXOR}) optimizes short rational proof horizon rather than wide continuous basins (achieving $82.56\%$ at $\sigma=0.15$ and $74.61\%$ at $\sigma=0.25$ directly under $R=2, H=7$, reported in Table~\ref{tab:noisy_xor}), we evaluate a distinct continuous wide-basin Quadro XOR seed under the smooth $R=256, M_{\max}=64$ potential of Eq.~\eqref{eq:smooth_nu}. Exploiting complex-conjugate symmetry $\tilde{\nu}(\bar{c}) = \tilde{\nu}(c)$, we run a deterministic search (\texttt{rng = 19692026}, budget $N = 160{,}000$ uniform candidates) over the upper half-plane $(c_x, c_y, s) \in [-1.45, 0.35] \times [0.0, 0.95] \times [0.04, 0.42]$ with strictly direct polarity ($+1$, zero sign bit), selecting the candidate maximizing $5\times 5$ local box accuracy ($\pm 0.35$) plus corner margin. Rounding $(c_x, c_y, s)$ to $4$ decimal places yields:
\begin{align}
    c_x &= -1.2170, \quad c_y = +0.3177, \nonumber \\
    s &= 0.0532 \quad (\ell = 1.274088),
    \label{eq:wide_seed}
\end{align}
with midpoint threshold $\tau = 0.200620$, positive separation margin $\Delta = \min_{y=1}\tilde{\nu} - \max_{y=0}\tilde{\nu} = 0.036093$, exact $6\text{-decimal}$ corner potentials $[0.182573, 0.218667, 1.000000, 0.171894]$, and post-rounding box-basin accuracy $93.00\%$ (Fig.~\ref{fig:surfaces}b). Crucially, quantizing all four scalars $(c_x, c_y, s, \tau)$ to IEEE~754 \texttt{float32} ($16\text{ B}$ total) preserves identical corner potentials to $6$ decimal places and identical accuracy across every tested noise level.

We benchmark all models operating directly on raw, unquantized continuous inputs $(x_1, x_2) \sim \mathcal{N}(\mathbf{u}_j, \sigma^2 \mathbf{I}_2)$ (no pre-binarization or nearest-corner snapping) across eight noise levels $\sigma \in \{0.00, 0.05, \dots, 0.35\}$, evaluating each fixed model on $N = 30$ independent Monte Carlo noise-realization batches of $400$ draws each ($12{,}000$ evaluations per noise level):
\begin{enumerate}
    \item \textbf{1969 Max-Margin Affine Perceptron:} Symmetric max-margin separator $\mathbb{I}[x_1 + x_2 > -1.0]$ matching Lean~4 Theorem~5 ($3$ scalars, exact $75.00\%$ noiseless ceiling and within $0.04\text{ pp}$--$0.31\text{ pp}$ of the per-$\sigma$ Bayes-optimal linear threshold).
    \item \textbf{Genuine 8-Byte Seeded SplitMix64 Control:} A true $64\text{-bit}$ (\texttt{uint64}) SplitMix64 seed (\texttt{seed = 17}, found deterministically without \texttt{if/elif} branches or input rounding) hashing raw IEEE~754 \texttt{float64} bit representations of $(x_1, x_2)$, testing the discontinuous hash-lookup hypothesis (note that smooth PRNG-seeded feature maps form a separate baseline class).
    \item \textbf{Strictly Layered 2-2-1 MLP (\texttt{float32}, $36\text{ B}$):} Analytic noiseless max-margin symmetric two-layer solution ($1$ hidden layer of $2$ sigmoid units, $9$ stored scalars), $u_1 = \sigma(6(x_1 + x_2 + 1))$, $u_2 = \sigma(6(-x_1 - x_2 + 1))$, $\hat{y} = \mathbb{I}[u_1 + u_2 \ge 1.5]$---a strong upper-bound reference for strictly layered $2\text{-}2\text{-}1$ MLPs.
    \item \textbf{Single-Seed Quadro Smooth Neuron (Ours):} Eq.~\eqref{eq:wide_seed} evaluated via Eq.~\eqref{eq:smooth_nu} ($\tilde{\nu} \ge \tau$, $0$ parameterized hidden layers), tested in both \texttt{float64} ($28\text{ B}$--$32\text{ B}$ w/$\tau$) and matched-precision \texttt{float32} ($16\text{ B}$ total w/$\tau$), alongside the exact Lean~4 $H=7, R=2$ witness ($3\text{ B}$ \texttt{int8}, $0\text{ B}$ $\tau$).
\end{enumerate}

\subsection{Continuous Noise Results and Statistical Significance}
\begin{figure*}[t]
\centering
\includegraphics[width=0.98\textwidth]{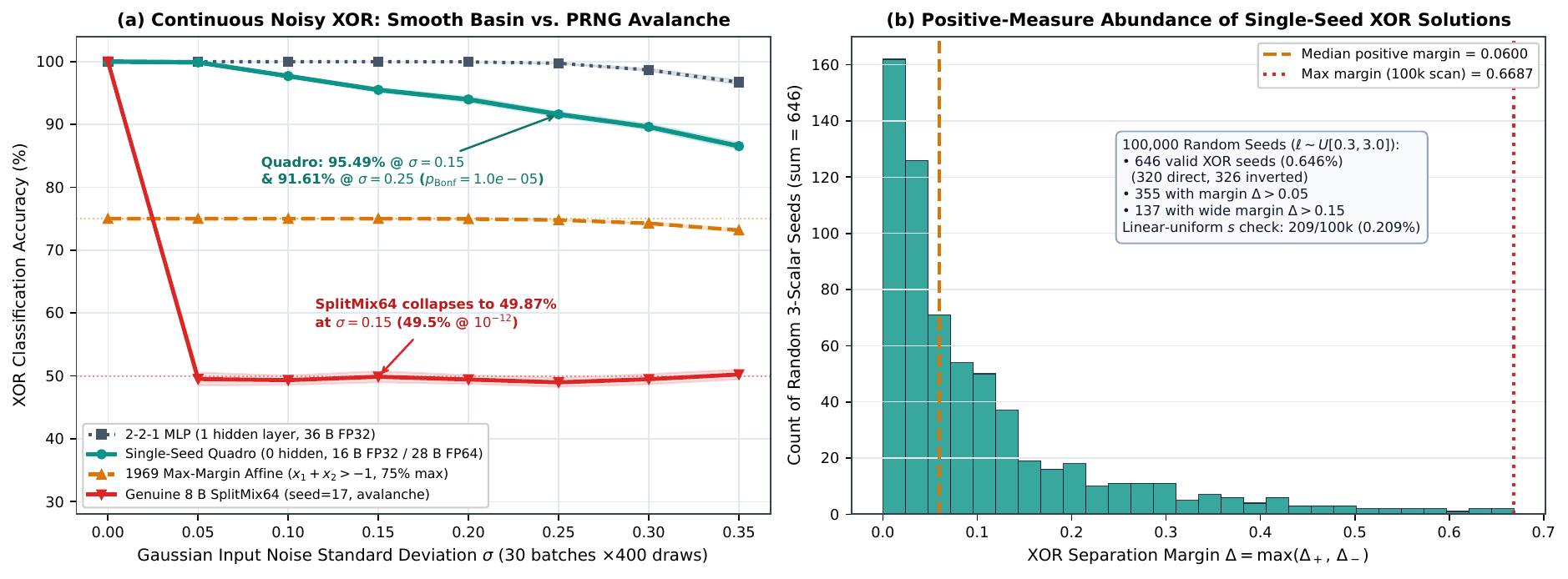}
\caption{\textbf{(a)} Continuous noisy XOR accuracy across $\sigma \in [0, 0.35]$ ($30$ Monte Carlo batches $\times 400$ draws, shaded $95\%$ Student-$t_{29}$ CIs): the genuine $8\text{-byte}$ SplitMix64 seed (\texttt{seed=17}) collapses to $49.50\%$ even at $\sigma = 10^{-12}$ ($49.87\%$ at $\sigma=0.15$), the optimal max-margin affine perceptron ($x_1+x_2>-1$) stays capped at $\le 75.00\%$, whereas our single-seed smooth Quadro neuron ($16\text{ B}$ FP32 / $28\text{ B}$ FP64) holds $95.49\%$ at $\sigma=0.15$ and $91.61\%$ at $\sigma=0.25$ ($30/30$ paired wins, $p_{\mathrm{Bonf}} \le 1.03 \times 10^{-5}$). \textbf{(b)} Global abundance scan of $100{,}000$ random seeds ($\ell \sim U[0.3, 3.0]$), uncovering $646$ valid XOR seeds ($0.646\%$: $320$ direct, $326$ inverted; median $\Delta = 0.0600$, max $\Delta = 0.6687$; linear-uniform $s$ sensitivity check: $209/100{,}000$, $0.209\%$).}
\label{fig:noisy_abund}
\end{figure*}

Table~\ref{tab:noisy_xor} reports mean $\pm$ 1 SD across the $30$ independent noise batches, and Fig.~\ref{fig:noisy_abund}a plots the corresponding $95\%$ Student-$t_{29}$ confidence intervals ($t_{0.975,29} = 2.0452$):

\begin{table*}[t]
\centering
\footnotesize
\caption{Continuous Noisy XOR Classification Accuracy (\%) Across $30$ Independent Monte Carlo Noise-Realization Batches ($400$ draws/batch $= 12{,}000$ evaluations per noise level $\sigma$; Mean $\pm$ 1 SD; $95\%$ Student-$t_{29}$ CIs plotted in Fig.~\ref{fig:noisy_abund}a).}
\label{tab:noisy_xor}
\resizebox{0.98\textwidth}{!}{%
\begin{tabular}{@{}l c c c c c c@{}}
\toprule
\textbf{Model} & \textbf{Hidden} & \textbf{Total Storage (incl.\ $\tau$)} & $\sigma = 0.00$ & $\sigma = 0.15$ & $\sigma = 0.25$ & $\sigma = 0.35$ \\
\midrule
1969 Max-Margin Affine ($x_1+x_2 > -1$) \cite{minsky1969perceptrons} & $0$ & $12\text{ B}$ ($3$ FP32) & $75.00 \pm 0.00$ & $75.00 \pm 0.00$ & $74.80 \pm 0.17$ & $73.17 \pm 0.69$ \\
Genuine 8-Byte SplitMix64 (\texttt{seed=17}) & $0$ & $8\text{ B}$ (\texttt{uint64}) & $100.00 \pm 0.00$ & $49.87 \pm 2.39$ & $48.98 \pm 1.97$ & $50.23 \pm 2.08$ \\
Strictly Layered $2\text{-}2\text{-}1$ MLP \cite{rumelhart1986learning} & $1$ ($2$ units) & $36\text{ B}$ ($9$ FP32) & $100.00 \pm 0.00$ & $100.00 \pm 0.00$ & $99.72 \pm 0.18$ & $96.70 \pm 0.95$ \\
\midrule
Lean~4 $H=7$ Witness ($R=2$, $\psi_7=8$) & $0$ & $3\text{ B}$ \texttt{int8} ($12\text{ B}$ FP32) & $100.00 \pm 0.00$ & $82.56 \pm 1.18$ & $74.61 \pm 1.41$ & $71.67 \pm 1.69$ \\
\textbf{Single-Seed Quadro Smooth (FP32 / FP64)} & \textbf{$0$} & \textbf{$16\text{ B}$ FP32} ($28\text{ B}$ FP64) & \textbf{$100.00 \pm 0.00$} & \textbf{$95.49 \pm 0.82$} & \textbf{$91.61 \pm 1.15$} & \textbf{$86.55 \pm 1.44$} \\
\bottomrule
\end{tabular}%
}
\end{table*}

\begin{itemize}
    \item \textbf{Bit-Level Refutation of Hash Memorization:} On exact binary corners ($\sigma=0$), the genuine $8\text{-byte}$ SplitMix64 seed (\texttt{seed=17}) scores $100.00\%$, yet under an infinitesimal perturbation of $\sigma = 10^{-12}$ it collapses immediately to $49.50\%$ ($49.51\%$ at $\sigma=0.05$, $49.87\%$ at $\sigma=0.15$, $48.98\%$ at $\sigma=0.25$, $50.23\%$ at $\sigma=0.35$). In stark contrast, the smooth Quadro neuron degrades smoothly across all eight noise levels: $99.87\%$ ($\sigma=0.05$), $97.69\%$ ($\sigma=0.10$), $95.49\%$ ($\sigma=0.15$, $95\%$ $t$-CI $[95.19, 95.80]$), $93.97\%$ ($\sigma=0.20$), $91.61\%$ ($\sigma=0.25$, $[91.18, 92.04]$), $89.61\%$ ($\sigma=0.30$), and $86.55\%$ ($\sigma=0.35$, $[86.01, 87.09]$)---with exact agreement between \texttt{float64} and $16\text{-byte}$ \texttt{float32}.
    \item \textbf{Statistically Overwhelming Separation Over Both Baselines:} Across all $m = 6$ primary paired comparisons ($3$ noise levels $\times 2$ baselines), the smooth Quadro neuron wins \textbf{$30/30$ paired batches} ($W = 0$; exact two-sided unanimous-sign probability $2 \cdot 2^{-30} = 1.86 \times 10^{-9}$, Bonferroni-adjusted $1.12 \times 10^{-8}$; two-sided normal-approximation Wilcoxon $p$-values below):
    \begin{itemize}
        \item $\sigma = 0.15$: $+20.49\text{ pp}$ vs.\ Max-Margin Linear ($p = 1.64 \times 10^{-6}$, $p_{\mathrm{Bonf}} = 9.83 \times 10^{-6}$), $+45.62\text{ pp}$ vs.\ SplitMix64 ($p = 1.72 \times 10^{-6}$, $p_{\mathrm{Bonf}} = 1.03 \times 10^{-5}$).
        \item $\sigma = 0.25$: $+16.81\text{ pp}$ vs.\ Linear ($p = 1.69 \times 10^{-6}$, $p_{\mathrm{Bonf}} = 1.02 \times 10^{-5}$), $+42.63\text{ pp}$ vs.\ SplitMix64 ($p = 1.71 \times 10^{-6}$, $p_{\mathrm{Bonf}} = 1.03 \times 10^{-5}$).
        \item $\sigma = 0.35$: $+13.38\text{ pp}$ vs.\ Linear ($p = 1.72 \times 10^{-6}$, $p_{\mathrm{Bonf}} = 1.03 \times 10^{-5}$), $+36.32\text{ pp}$ vs.\ SplitMix64 ($p = 1.72 \times 10^{-6}$, $p_{\mathrm{Bonf}} = 1.03 \times 10^{-5}$).
    \end{itemize}
    \item \textbf{Candid Comparison Against Multi-Layer Strips and Exact $H=7$ Horizon:} The strictly layered $2\text{-}2\text{-}1$ MLP retains a wider continuous margin ($99.72\%$ vs.\ $91.61\%$ at $\sigma=0.25$, $96.70\%$ vs.\ $86.55\%$ at $\sigma=0.35$) because its two hidden units carve an unbounded linear diagonal band of half-width $1/\sqrt{2} \approx 0.707$. Likewise, evaluating the short-horizon $H=7, R=2$ Lean~4 witness directly under noise achieves $96.85\%$ at $\sigma=0.05$ and $82.56\%$ at $\sigma=0.15$ before dipping to $74.61\%$ at $\sigma=0.25$, confirming that wide continuous noise resilience benefits specifically from the smooth $R=256$ potential.
\end{itemize}

\subsection{Global Seed-Space Abundance (\texorpdfstring{$N = 100{,}000$}{N = 100,000})}
\label{sec:abundance}
To test whether single-seed XOR solutions occupy positive measure rather than fragile isolated points, we evaluate $100{,}000$ random seeds drawn uniformly from the bounded seed box $(c_x, c_y, \ell) \in [-1.6, 0.5] \times [-1.1, 1.1] \times [0.3, 3.0]$ (log-uniform in aperture $s = 10^{-\ell}$) and compute $\Delta = \max(\Delta_+, \Delta_-)$, where $\Delta_+ = \min(\tilde{\nu}_{01}, \tilde{\nu}_{10}) - \max(\tilde{\nu}_{00}, \tilde{\nu}_{11})$ and $\Delta_- = \min(\tilde{\nu}_{00}, \tilde{\nu}_{11}) - \max(\tilde{\nu}_{01}, \tilde{\nu}_{10})$. As shown in Fig.~\ref{fig:noisy_abund}b, \textbf{$646 / 100{,}000$ ($0.646\%$)} yield strictly positive XOR margins---comprising $320$ direct-polarity XOR seeds ($0.320\%$, no sign bit) and $326$ inverted-polarity XOR (direct XNOR) seeds ($0.326\%$)---including $355$ with $\Delta > 0.05$ and $137$ with $\Delta > 0.15$ (minimum $\Delta = 2.46 \times 10^{-4}$, median $0.0600$, maximum $0.6687$). Under a linear-uniform aperture prior $s \sim U[10^{-3}, 10^{-0.3}]$ ($N = 100{,}000$), positive-measure abundance remains decisive at \textbf{$209 / 100{,}000$ ($0.209\%$)} ($116$ direct, $93$ inverted, $119$ with $\Delta > 0.05$, max $\Delta = 0.7495$). For finite $M_{\max}=64$ and $R=256$, $\tilde{\nu}(c)$ is locally constant ($C^\infty$) on an open neighborhood of $\mathcal{M}$ and smooth outside the measure-zero union of algebraic escape-shell curves $\mathcal{S} = \bigcup_{k=1}^{64}\{|z_k(c)| = R\}$, across which jump magnitudes are bounded by $< 10^{-7}$. Because every discovered witness satisfies $\Delta \ge 2.46 \times 10^{-4} \gg 10^{-7}$, every valid seed resides inside a non-empty open Euclidean ball in $\mathbb{R}^3$.

\section{Comparison with Prior Art, Matched-Precision Accounting, and Limitations}
\label{sec:discussion}

\subsection{Positioning Against Prior Single-Unit XOR Paradigms}
Table~\ref{tab:storage} positions the single-seed Quadro neuron accurately against both classical MLPs and prior non-affine single-neuron mechanisms across matched precisions (\texttt{int8}, \texttt{float32}, and \texttt{float64}):
\begin{itemize}
    \item \textbf{Complex-Valued Single Neuron (Nitta, 2003/2004 \cite{nitta2003solving, nitta2004orthogonality}):} Solves XOR without hidden layers by encoding $(x_1, x_2)$ as a single complex input $z = x_1 + i x_2$ with $1$ complex weight and $1$ complex bias ($4$ real scalars $= 16\text{ B}$ in \texttt{float32}; a $2\text{-complex-input}$ variant stores $6$ scalars $= 24\text{ B}$ without guaranteed orthogonality on real inputs). Because the two orthogonal lines $\operatorname{Re}(wz+\theta)=0$ and $\operatorname{Im}(wz+\theta)=0$ align directly with the coordinate axes, Nitta's neuron achieves the exact Bayes-optimal quadrant boundary $x_1 x_2 < 0$ for isotropic Gaussian noisy XOR ($\approx 99.97\%$ at $\sigma=0.25$). Crucially, however, Nitta's split-complex step activation emits a $4\text{-valued}$ complex quadrant code $\{0, 1, i, 1+i\}$ (requiring multi-class quadrant grouping or a non-monotonic quadrant-XOR readout), whereas our Quadro neuron uses a single monotone real scalar threshold $\psi \ge \tau$ (and $0$ threshold bytes in Lean~4) over a task-agnostic dynamical plane that scales to constant-storage procedural synthesis \cite{dagli2026fns, dagli2026oed}.
    \item \textbf{Biological Dendritic dCaAP Neuron (Gidon et~al., 2020 \cite{gidon2020dendritic}):} Demonstrates that human layer~2/3 pyramidal dendrites compute XOR through a non-monotonic activation peaking at intermediate excitation and dropping at high excitation. Our continuous Quadro neuron realizes an analogous geometric non-monotonicity: traversing from $(-1,-1)$ across the $\partial\mathcal{M}$ filament to $(+1,+1)$, $\tilde{\nu}$ rises sharply into the diagonal ridge and falls on the far side.
    \item \textbf{Matched-Precision End-to-End Byte Accounting:} Table~\ref{tab:storage} eliminates any precision asymmetry. In \texttt{float32}, strictly layered $2\text{-}2\text{-}1$ MLPs store $36\text{ B}$ ($9$ scalars; skip-connected $2\text{-}1\text{-}1$ MLPs \cite{rumelhart1986learning} store $28\text{ B}$ across $7$ scalars) and Nitta's $1\text{-}1$ complex neuron stores $16\text{ B}$ ($4$ scalars), whereas our Lean~4 $16/16$ basis stores $12\text{ B}$ ($0\text{ B}$ threshold) and our smooth continuous Quadro neuron stores $16\text{ B}$ total (yielding the exact same $95.49\% / 91.61\% / 86.55\%$ accuracy as \texttt{float64}). Under uniform \texttt{int8} quantization, a rescaled $2\text{-}2\text{-}1$ MLP occupies $9\text{ B}$ across two weight matrices whereas our Lean~4 $16/16$ basis occupies $3\text{ B}$ ($0\text{ B}$ threshold, $0$ hidden layers).
\end{itemize}

\begin{table*}[t]
\centering
\footnotesize
\caption{Matched-Precision Architectural and End-to-End Storage Comparison Across XOR Paradigms (Including All Thresholds/Biases).}
\label{tab:storage}
\resizebox{0.98\textwidth}{!}{%
\begin{tabular}{@{}l c c c c c@{}}
\toprule
\textbf{Architecture / Mechanism} & \textbf{Hidden} & \textbf{Weights} & \textbf{Matched FP32} & \textbf{Int8 / FP64 Total} & \textbf{Readout \& Formal Status} \\
\midrule
1969 Max-Margin Affine \cite{minsky1969perceptrons} & $0$ & $1$ vec ($2$ wts) & $12\text{ B}$ (fails: $75\%$) & $3\text{ B}$ / $24\text{ B}$ & Monotone $\mathbb{R}$; Lean~4 Imposs.\ (Thms.~1--6) \\
Strictly Layered $2\text{-}2\text{-}1$ MLP \cite{rumelhart1986learning} & $1$ ($2$ units) & $2$ ($W_1, W_2$) & $36\text{ B}$ ($9$ FP32) & $9\text{ B}$ / $72\text{ B}$ & Monotone $\mathbb{R}$; classical ($28\text{ B}$ w/ skip $2\text{-}1\text{-}1$) \\
Complex Neuron ($1\text{-}1$) \cite{nitta2003solving, nitta2004orthogonality} & $0$ & $1$ complex wt & $16\text{ B}$ ($4$ FP32) & --- / $32\text{ B}$ & $4$-valued / quad-XOR; analytic (unformalized) \\
Genuine SplitMix64 Control & $0$ & $0$ & $8\text{ B}$ (\texttt{uint64}) & $8\text{ B}$ (avalanche) & Discontinuous hash (collapses @ $\sigma > 0$) \\
\midrule
\textbf{Quadro Lean~4 $16/16$ Basis ($\psi_7 = 8$)} & \textbf{$0$} & \textbf{$0$} & \textbf{$12\text{ B}$} ($0\text{ B}$ $\tau$) & \textbf{$3\text{ B}$ \texttt{int8} / $24\text{ B}$ FP64} & \textbf{Fixed $\psi_7=8$; Certified (\texttt{0 sorry}, Thms.~7--27)} \\
\textbf{Quadro Smooth Continuous XOR} & \textbf{$0$} & \textbf{$0$} & \textbf{$16\text{ B}$} ($4$ FP32) & --- / $28\text{ B}$--$32\text{ B}$ & \textbf{Monotone $\tilde{\nu}\ge\tau$; $95.49\%$ @ $\sigma=0.15$} \\
\bottomrule
\end{tabular}%
}
\end{table*}

\subsection{Scope Boundaries and Future Directions}
We highlight three deliberate boundaries of this study:
\begin{enumerate}
    \item \textbf{Compute-for-Storage Trade-Off:} Eliminating parameterized hidden layers and stored weight matrices trades persistent memory fetches for deterministic arithmetic: evaluating a Quadro seed takes at most $7$ complex squarings in the Lean~4 certificate and at most $64$ iterations in the continuous $R=256$ smooth kernel. Quantifying energy break-even points on embedded silicon requires dedicated hardware profiling.
    \item \textbf{Continuous Noise Margin vs.\ Linear-Strip and Quadrant Baselines:} Under heavy Gaussian noise ($\sigma \ge 0.25$), the single-seed Quadro neuron trails the $2\text{-}2\text{-}1$ MLP by $8.1$--$10.2\text{ pp}$ (and Nitta's Bayes-optimal orthogonal cross) because finite-horizon escape contours curve locally rather than extending as infinite linear corridors. Whether alternative geometric sampling stencils or boundary-aware seed optimization narrow this margin gap remains an open research question.
    \item \textbf{Higher-Order Parity and Expressivity Scaling:} This work deliberately restricts scope to the canonical Quadro ($2\times 2$) aperture and the complete $16/16$ two-input Boolean basis ($d = 2$). Extending formal and empirical analysis to $N\text{-bit}$ parity ($d \ge 3$), comparative aperture geometries, capacity ceilings, and multi-gate seed sharing is left to future work.
\end{enumerate}

\section{Conclusion}
\label{sec:conclusion}

Minsky and Papert's 1969 linear-separability obstruction remains an immutable theorem for order-$1$ affine hyperplanes, yet parity computation does not require parameterized hidden layers or stored synaptic weight matrices. By anchoring a canonical Quadro ($2\times 2$) aperture to a single $3\text{-scalar}$ coordinate seed along the complex quadratic boundary $\partial\mathcal{M}$, we delivered a pure, zero-warning, zero-\texttt{sorry} Lean~4.21.0 verification ($27$ theorems) unifying affine impossibility over $\mathbb{Z}^4$ and $\mathbb{Q}^4$ with constructive single-seed solutions for XOR, XNOR, and all $16/16$ two-input Boolean functions under one zero-parameter boundedness predicate ($\psi_7 = 8$, $0$ stored threshold bytes, $3\text{ B}$ in \texttt{int8} / $12\text{ B}$ in \texttt{float32} / $24\text{ B}$ in \texttt{float64}). Complemented by $30\text{-batch}$ continuous noisy XOR experiments refuting genuine $8\text{-byte}$ SplitMix64 avalanche collapse ($95.49\%$ vs.\ $49.87\%$ at $\sigma=0.15$ and $49.50\%$ at $\sigma=10^{-12}$, $30/30$ paired wins, $p_{\mathrm{Bonf}} \le 1.03 \times 10^{-5}$) and positive-measure seed abundance across both log-uniform ($0.646\%$) and linear-uniform ($0.209\%$) priors, these results establish a machine-checked minimal foundation for constant-storage procedural neural computation. All Lean~4 proofs, portable benchmark scripts, figure generators, and SHA-256 sealed telemetry are released openly at \url{https://github.com/pCwOrM/fractal-neural-synthesis}.

\section*{Acknowledgments and Competing Interests}
The authors acknowledge institutional support from ITouch Systems (\c{C}ukurova University Technopark, Adana, T\"{u}rkiye) and thank Bekirhan Da\u{g}l\i\ for technical encouragement. \textit{Competing Interests:} The procedural coordinate-seed architectures analyzed in this work are related to pending national patent application \textbf{TR 2026/016285} (filed September 22, 2026 at the Turkish Patent and Trademark Office, T\"{U}RKPATENT; inventors: V.~Da\u{g}l\i, Dr.~Z.~Da\u{g}l\i, and D.~Da\u{g}l\i).

\bibliographystyle{IEEEtran}
\bibliography{references}

\end{document}